\documentclass[conference]{IEEEtran}
\IEEEoverridecommandlockouts

\usepackage{cite}
\usepackage{amsmath,amssymb,amsfonts}
\usepackage{graphicx}
\usepackage{textcomp}
\usepackage{xcolor}
\usepackage{algorithm}
\usepackage{algorithmic}
\usepackage{hyperref}
\usepackage{booktabs}
\usepackage{multirow}
\usepackage{enumitem}
\hypersetup{hidelinks}
\def\BibTeX{{\rm B\kern-.05em{\sc i\kern-.025em b}\kern-.08em
    T\kern-.1667em\lower.7ex\hbox{E}\kern-.125emX}}
\begin{document}
\title{StruJEPA for Elastic AI-RAN Inference: Structure-Masked Predictive Learning and Budget-Aware Deployment}
\hypersetup{
  pdftitle={StruJEPA for Elastic AI-RAN Inference:
  Structure-Masked Predictive Learning and Budget-Aware Deployment},
  pdfauthor={Kuiyuan Ding, Caili Guo, Yang Yang, Jiangbo Dong, Dong Wei, and Meng Zhang},
  pdfsubject={Elastic inference for AI-RAN},
  pdfkeywords={AI-RAN, Open RAN, elastic inference,
  joint-embedding predictive architecture}
}
\author{
Kuiyuan Ding, \textit{Student Member, IEEE},
Caili Guo, \textit{Senior Member, IEEE},
Yang Yang, \textit{Senior Member, IEEE},\\
Jiangbo Dong,
Dong Wei,
and Meng Zhang
\thanks{
Kuiyuan Ding, Caili Guo, and Yang Yang are with the Beijing Key Laboratory of Network System Architecture and Convergence, School of Information and Communication Engineering, Beijing University of Posts and Telecommunications, Beijing 100876, China
(e-mail: \{dingkuiyuan, guocaili, yangyang01\}@bupt.edu.cn).
}
\thanks{
Jiangbo Dong is with China Mobile Design Institute Co., Ltd., Beijing 100080, China
(e-mail: dongjiangbo@cmdi.chinamobile.com).
}
\thanks{
Dong Wei and Meng Zhang are with the Institute of Information Engineering, Chinese Academy of Sciences, Beijing 100085, China
(e-mail: \{weidong, zhangmeng\}@iie.ac.cn).
}
}

\IEEEaftertitletext{\vspace{-2.0em}}
\maketitle

\begin{abstract}
Deploying artificial intelligence (AI) in radio access networks (RANs) requires inference models that can adapt to dynamic computation budgets while meeting stringent latency constraints. However, most existing AI-RAN studies focus on optimizing task accuracy for fixed model architectures, largely overlooking the necessity of elastic deployment. To address this limitation, this paper proposes a structure-masked joint embedding predictive architecture (StruJEPA), an elastic inference framework based on structure-masked predictive learning for AI-RAN. StruJEPA formulates each elastic subnet as a structure-masked view of the full model. During training, a shared completion block provides learnable representations for the missing components, while a layer-aware structure predictor maps these shared representations to layer-specific structural priors, enabling compact subnets to better approximate the functional behavior of the full model. A two-stage training process first learns structural priors through structure-completion warmup and then fine-tunes the deployable elastic backbone over multiple width--depth configurations, with all auxiliary completion modules removed during inference. 
At deployment, an online calibration-based budget-aware policy updates subnet risks from completed samples and maps each runtime budget to the lowest-risk feasible subnet with negligible decision overhead.
Experiments on channel estimation show that StruJEPA achieves $-31.00$ dB MSE under a $0.332$~ms latency budget, outperforming the strongest feasible elastic baseline by $4.67$~dB.
\end{abstract}


\section{Introduction}\label{sec:intro}

The radio access network (RAN) in sixth-generation (6G) wireless systems is expected to natively integrate artificial intelligence (AI) to reduce operational cost and enable intelligent network decision-making~\cite{10360202}. In this paradigm, AI models are increasingly embedded into air-interface processing, channel state information (CSI) acquisition, radio resource management, traffic prediction, and network orchestration.

Recent AI-RAN studies have demonstrated learning-based spectrum awareness, interference-aware precoding, O-RAN scheduling, and network slicing~\cite{Mutescu2025,Ntassah2025PMI,Sohaib2024,Yungaicela2025RSLAQ}. However, these studies mainly focus on task accuracy, control performance, or resource allocation quality, while the inference cost of the AI model itself is less explicitly considered. This limitation is critical for practical RAN deployment, where AI inference must satisfy air-interface timing constraints, coexist with baseband and protocol-stack workloads, and remain stable under time-varying traffic loads and computing resources.

A straightforward solution is to design compact AI models with reduced complexity. Existing wireless AI studies have explored fixed lightweight designs for CSI feedback, OFDM channel estimation, and semantic communication, such as CsiNet~\cite{wen2018csinet}, DeepCMC~\cite{yang2019deepcmc}, A-MMSE~\cite{ha2025ammse}, AdaFortiTran~\cite{guler2025adafortitran}, and lightweight task-oriented semantic communication~\cite{liu2025lightweighttosc}. Nevertheless, these methods usually produce a fixed inference graph after training. A fixed small model may satisfy strict latency budgets but sacrifice accuracy under relaxed resources, whereas a fixed large model may provide better performance but violate latency constraints under resource congestion. 

Moreover, the available computing resources and timing budgets may fluctuate with traffic load, channel dynamics, scheduling pressure, and co-located workloads. Consequently, a fixed AI model lacks the runtime flexibility required to consistently satisfy RAN-specific latency constraints. This mismatch motivates elastic inference, where a single trained model supports multiple subnets with different computational costs. Each subnet refers to a structurally masked sub-network derived from the full model by reducing width and/or depth, sharing the same parameter space but activating only a subset of computation paths. By adjusting structural dimensions such as width and depth, an elastic model can select a suitable subnet according to the current latency or computation budget. Representative methods include Slimmable Neural Networks~\cite{yu2018slimmable}, Once-for-All~\cite{cai2020once}, and DynaBERT~\cite{hou2020dynabert}. Related studies on wireless communications have also explored adaptive feature selection and variable-depth inference~\cite{zhang2024udeepsc}\cite{yassine2020mpnet}. These methods indicate that elastic inference is promising for AI-RAN under time-varying channel conditions, traffic loads, and computing-resource availability.

However, existing elastic methods usually train each subnet as a smaller yet complete model using supervised losses, output distillation, or feature alignment. This overlooks the structural nature of width--depth reduction. When certain components of a neural network (NN) are removed, the resulting subnet is not merely a smaller model, but a structure-masked view of the full model with missing computational functions. Without explicitly modeling such structural missingness, subnets may meet latency or MAC budgets but suffer representation degradation, especially under aggressive compression. Specifically, there are two main issues to be solved:

\noindent\textbf{Challenge 1:} \emph{How can elastic AI models for AI-RAN be trained such that compact subnets can preserve representation quality and task performance despite the structural functions lost during aggressive compression?}

\noindent\textbf{Challenge 2:} \emph{How can a deployment policy select a high-performing feasible subnet under varying resource budgets and data distributions without introducing notable overhead?}

To address these challenges, we develop StruJEPA, a structure-masked joint embedding predictive architecture for elastic inference in AI-RAN. The key idea is to reformulate elastic subnet training as a structure-masked predictive representation learning problem, in which the full model serves as the target view and each subnet serves as a structure-masked context view. Unlike conventional JEPAs that mask input data, StruJEPA constructs predictive views in the model-structure space and uses a shared completion block with a structure predictor to model missing structural components. Through two-stage training, StruJEPA improves compact subnet representations while retaining only the elastic backbone for inference. During deployment, an online calibration-based budget-aware policy then maps runtime budgets to feasible subnets with negligible selection overhead.

\begin{itemize}[leftmargin=*] 

    \item We propose StruJEPA, a structure-masked joint embedding predictive architecture for elastic AI-RAN inference. It formulates each compact subnet as a structure-masked view of the full model, accounting for the structural functions removed by width--depth compression. This formulation provides a unified perspective for preserving representation quality across heterogeneous elastic configurations. 
    
    \item We develop a two-stage structure-masked predictive learning scheme that learns structural priors for width-masked components through a shared completion block and layer position embedding, and fine-tunes the deployable backbone. This design improves the performance of aggressively compressed subnets without increasing their deployment-time computation or modifying their inference graphs. 
    
    \item We design an online calibration-based budget-aware deployment policy that estimates subnet risks from previously completed samples and selects the lowest-risk feasible subnet with negligible online decision overhead. This policy enables the elastic model to adapt to varying runtime budgets and deployment distributions without evaluating multiple candidate subnets for each request. 
    
\end{itemize}

Experiments show consistent low-resource gains across four backbones. At $0.332$~ms on A-MMSE, StruJEPA reaches $-31.00$ dB MSE, outperforming DynaBERT and OFA by $4.67$~dB and $7.35$~dB, respectively. The online calibration policy also approaches the Oracle: Under a $0.880$~ms AdaFortiTran budget, it achieves $-12.37$~dB MSE, within $0.03$~dB of the Oracle and outperforming the best baseline by $0.97$~dB.

\section{Related Work}\label{SECTION2}

AI-RAN introduces learning-based modules into radio access networks to support air-interface processing, CSI feedback, radio resource management, network management, and network orchestration~\cite{airan2026aiforran}. In open and disaggregated RAN architectures, these AI functions are expected to coexist with conventional protocol-stack workloads and near-real-time control loops~\cite{polese2023understanding}. Therefore, model efficiency is not only a general deployment concern, but also a prerequisite for satisfying channel-coherence, scheduling, and fronthaul-related latency budgets. Existing work falls into two categories: Fixed lightweight models and dynamic elastic inference.

\subsection{Typical Lightweight AI-RAN Models}

Typical lightweighting reduces the computational or storage cost of AI models while keeping a fixed inference graph. General compression techniques, including pruning, quantization, knowledge distillation, and low-precision inference, provide common tools for reducing parameter size, memory traffic, and execution latency~\cite{han2015deepcompression,hinton2015distilling,jacob2018quantization}. In wireless communication tasks, this idea often appears as task-specific compact modeling. For CSI feedback, CsiNet formulates massive-MIMO CSI compression as an autoencoder problem~\cite{wen2018csinet}, while DeepCMC combines convolutional compression with quantization and entropy coding~\cite{yang2019deepcmc}. For OFDM channel estimation, learning-based denoising and super-resolution methods reduce the need for explicit channel-statistics computation~\cite{soltani2019deepchannel}. More recent designs further pursue inference-efficient structures, such as A-MMSE with attention-derived linear filters~\cite{ha2025ammse} and AdaFortiTran with compact convolution-Transformer modeling~\cite{guler2025adafortitran}. In semantic communication, lightweight task-oriented semantic communication uses distillation from large AI models to reduce model size and latency~\cite{liu2025lightweighttosc}.
These methods show that fixed lightweight models can reduce AI-RAN inference cost and help approach air-interface deadlines. However, their inference graphs are determined before deployment. Once the number of channels, layers, compression ratios, or quantization bits is fixed, the model cannot adapt to time-varying user traffic, channel dynamics, scheduling pressure, or shared RAN computing resources. A fixed small model may preserve latency but sacrifice accuracy under relaxed budgets, whereas a fixed large model may violate latency constraints under resource congestion. This limitation motivates dynamic lightweighting and elastic inference.

\subsection{Dynamic Lightweighting and Elastic Inference}

Dynamic neural networks adapt their active computation according to inputs, confidence, or resource budgets, and have been studied through early exiting, dynamic depth, dynamic width, conditional execution, and dynamic routing~\cite{han2021dynamicnnsurvey}. Early-exit methods stop inference at intermediate classifiers when the current confidence is sufficient~\cite{teerapittayanon2016branchynet}, but they mainly adjust the exit depth and do not directly construct a family of nested submodels with consistent internal representations.

Elastic-width and elastic-depth methods better match AI-RAN resource adaptation. Slimmable Neural Networks train one network to execute at multiple channel widths~\cite{yu2018slimmable}, and Universally Slimmable Networks extend this idea to arbitrary widths through improved training and calibration~\cite{yu2019universally}. Once-for-All trains a supernet from which subnets with different widths, depths, kernel sizes, and resolutions can be specialized for deployment constraints~\cite{cai2020once}. For Transformer-style models, DynaBERT supports adaptive width and depth through progressive distillation~\cite{hou2020dynabert}, while MatFormer builds nested Transformer substructures for elastic inference~\cite{devvrit2024matformer}. These methods establish the paradigm of training a shared supernet once and selecting a cost-matched subnet at runtime.

Wireless communications and AI-RAN have begun to exploit adaptive computation, although explicit elastic inference for AI-RAN remains limited. U-DeepSC reduces transmission and inference overhead by dropping redundant feature vectors according to task and channel conditions~\cite{zhang2024udeepsc}. mpNet varies the depth of an unfolded network for massive-MIMO channel estimation according to channel conditions~\cite{yassine2020mpnet}. At the system level, collaborative edge AI inference over Cloud-RAN studies the interaction among sensing noise, over-the-air aggregation, fronthaul quantization, and inference accuracy under resource constraints~\cite{chen2024cloudranedgeai}. Recent AI-RAN-oriented studies further explore dynamic orchestration beyond a single model, such as distributed speculative LLM inference for collaborative RAN intelligence~\cite{zheng2025distributedspeculative} and NAS-based traffic prediction for O-RAN controllers~\cite{du2025agenticnasairan}. These studies indicate that AI-RAN requires elasticity at both model and system levels.

Nevertheless, existing elastic methods still leave an important gap for compact subnets. Most of them optimize each subnet using supervised losses, output distillation, or feature alignment, but still treat the subnet as a smaller complete model rather than a structure-masked view of the full model. Under aggressive width--depth reduction, the removed components may correspond to missing structural functions, such as local correlation extraction, long-range dependency modeling, or high-level semantic transformation. As a result, compact subnets may satisfy latency or computation budgets but suffer representation degradation. This observation motivates StruJEPA, which formulates width--depth reduction as model-structure masking. In StruJEPA, the full model serves as the target view, while each compact subnet serves as a structure-masked context view. A shared completion block provides common structural priors for the missing components, while an LPE-conditioned structure predictor maps these priors to layer-specific structural targets. This mechanism enables compact subnets to better preserve the functional and representational behavior of the full model. For deployment, rather than relying on input-dependent routing or confidence-based early exiting, whose benefits depend on predictable sample-specific preferences and sufficiently low decision overhead, StruJEPA separates subnet training from policy design and adopts an online calibration-based budget-aware deployment policy. The details are illustrated in Section~\ref{section:StruJEPA} and Section~\ref{policy}.

\section{Structure-Masked Predictive Learning}
\label{section:StruJEPA}

\subsection{Problem Formulation and Challenges}
\label{subsec:problem_formulation}

As discussed in Section~\ref{SECTION2}, elastic inference constructs a family of width--depth subnets from a shared backbone. Let $\mathcal{S}$ denote the candidate elastic-subnet set, where each subnet $s\in\mathcal{S}$ corresponds to a specific width--depth configuration. Within the full parameter space $\Theta$, $\theta$ denotes the shared parameters of the elastic backbone, while $\theta(s)$ denotes the subset of parameters activated by subnet $s$. The inference model instantiated by $s$ is denoted by $f_{\theta(s)}(\cdot)$.

The first problem is to learn a single shared parameter vector such that all candidate subnets achieve competitive task performance and can be written as
\begin{equation}
\theta^{*}
=
\arg\min_{\theta\in\Theta}
\frac{1}{|\mathcal{S}|}
\sum_{s\in\mathcal{S}}
\mathbb{E}_{(x,y)\sim\mathcal{D}}
\left[
\mathcal{L}_{\mathrm{sup}}
\left(
f_{\theta(s)}(x),y
\right)
\right].
\label{eq:elastic_training_problem}
\end{equation}

Although Eq.~\eqref{eq:elastic_training_problem} resembles standard empirical risk minimization, the subnet objectives are strongly coupled because different subnets share overlapping parameters. Updates for one configuration may therefore affect others and introduce optimization conflicts. Moreover, aggressive width--depth reduction removes structural components and weakens subnet representation capacity, while the supervised loss only constrains final predictions without explicitly modeling the lost structural functions. Consequently, directly optimizing Eq.~\eqref{eq:elastic_training_problem} may preserve the performance of large subnets but lead to severe degradation in highly compressed ones. The first challenge is therefore to preserve structural knowledge across heterogeneous subnets while keeping each subnet independently deployable.

After the elastic backbone has been trained, a distinct deployment problem remains. At request time $t$, let $\epsilon_t$ denote the available inference budget and let
\begin{equation}
\mathcal{S}_{\epsilon_t}
=
\left\{
s\in\mathcal{S}
\,\middle|\,
C(s)\leq\epsilon_t
\right\}
\end{equation}
denote the corresponding feasible subnet set, where $C(s)$ represents the total request-path cost associated with selecting and executing subnet $s$. Let $\mathcal{D}_t$ denote the current deployment distribution. The ideal budget-level subnet is
\begin{equation}
s_t^{*}(\epsilon_t)
=
\arg\min_{s\in\mathcal{S}_{\epsilon_t}}
\mathbb{E}_{(x,y)\sim\mathcal{D}_t}
\left[
\mathcal{L}_{\mathrm{sup}}
\left(
f_{\theta^{*}(s)}(x),y
\right)
\right].
\label{eq:budget_selection_problem}
\end{equation}

Eq.~\eqref{eq:budget_selection_problem} characterizes the ideal budget-level decision under the true deployment distribution. In practice, neither this distribution nor its complete labeled samples are directly available: Exact targets may remain unobservable after inference, and only limited delayed labels or proxy targets may be obtained from completed requests. The expected subnet risk must therefore be approximated by empirical risk on an available calibration set. Since the deployment distribution may drift with changing channel, traffic, and workload conditions, estimates from a fixed offline dataset may become outdated and require online updates. Meanwhile, evaluating multiple candidate subnets on the request path would introduce additional latency. The second challenge is thus to maintain up-to-date empirical risk estimates while enabling low-overhead budget-aware subnet selection.

The two problems are coupled but distinct: The first determines the quality of the elastic subnet family, whereas the second determines how the trained family is used under dynamic deployment constraints. The remainder of this section develops the structure-masked predictive learning method for the first problem, while Section~IV addresses the second problem through online calibration.

\subsection{Basic Architecture}\label{subsec:basic_architecture}

\begin{figure}[t]
    \centering
    \includegraphics[width=.97\linewidth]{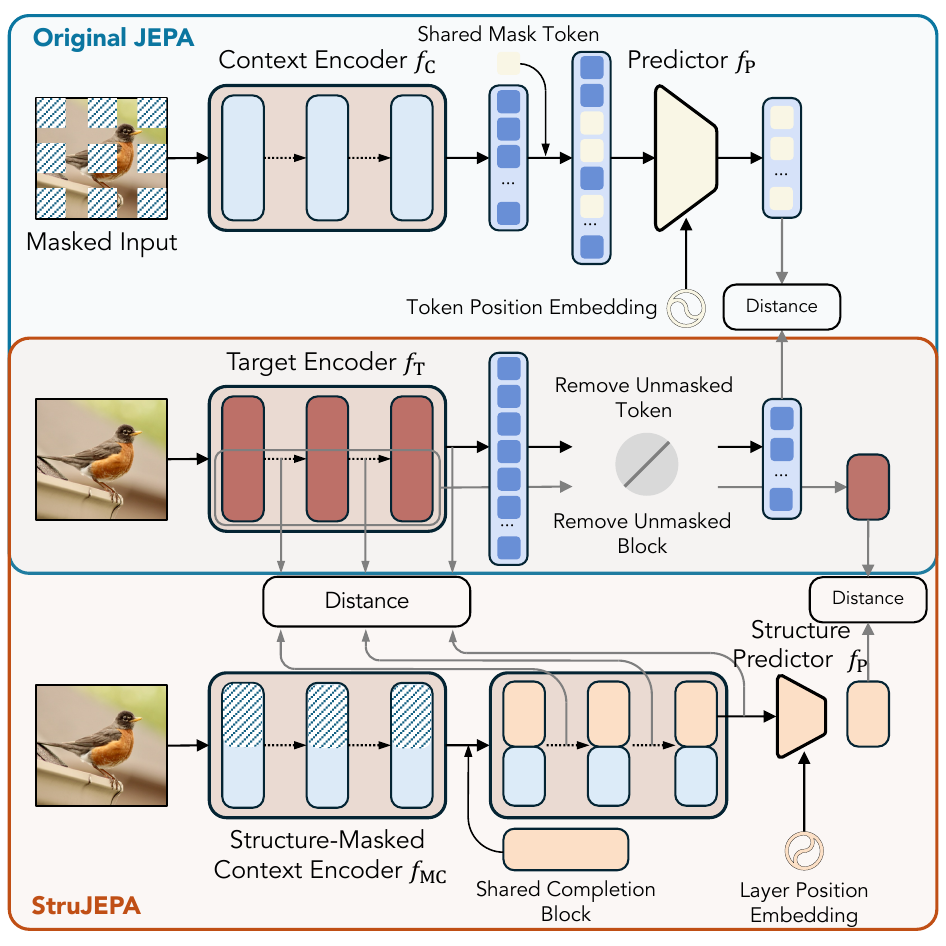}
    \caption{Architecture of the proposed StruJEPA framework.}
    \label{fig:StruJEPA}
\end{figure}

StruJEPA is inspired by the representation-prediction principle of JEPA. As illustrated in Fig.~\ref{fig:StruJEPA}, the original JEPA~\cite{lecun2022path} predicts target representations of masked input patches in latent space, where the context encoder observes a masked input view, the target encoder observes the corresponding unmasked view, and a predictor $f_{\mathrm{P}}$ maps context representations to target representations. The masked patches are represented by a learnable mask token with positional embeddings.

StruJEPA extends this idea from input-level masked prediction to model-structure-level prediction. In elastic inference, a compact subnet is obtained by reducing the model width or depth, thereby removing part of its computational components from the full model. Therefore, the missing information lies in the network structure. StruJEPA accordingly formulates each compact subnet as a structure-masked context encoder $f_{\mathrm{MC}}$ and uses the well-trained full model as the target encoder $f_{\mathrm{T}}$. Unlike the original JEPA, StruJEPA does not mask input data. Instead, it masks the structure of the context encoder. The structural mask is controlled by a width multiplier $w \in (0,1]$ and a depth multiplier $d \in (0,1]$, which determine the retained channel dimension and layer depth, respectively. A subnet under a given configuration is denoted as $f_{\mathrm{MC}}(\cdot \mid w,d)$.

The target encoder $f_{\mathrm{T}}$ is assumed to consist mainly of a stack of blocks with the same architectural structure. The context encoder $f_{\mathrm{MC}}$ is initialized as a copy of $f_{\mathrm{T}}$. To model the removed structural components, StruJEPA introduces a shared trainable completion block. For the masked components of $f_{\mathrm{MC}}(\cdot \mid w,d)$, the corresponding components in this shared completion block serve as learnable structural completion components and are fed into the structure predictor to estimate their counterparts in $f_{\mathrm{T}}$. Analogous to a JEPA mask token, the shared completion block represents components masked in model-structure space rather than input space.

Because masked components at different depths usually have different functional roles, the predictor is further conditioned on LPE. During training, $f_{\mathrm{MC}}(\cdot \mid w,d)$, the shared completion block, and the predictor are optimized jointly. The objective includes component-level alignment, which matches the predicted masked structural components to their counterparts in $f_{\mathrm{T}}$, and representation-level alignment, which aligns the output representations of $f_{\mathrm{MC}}(\cdot \mid w,d)$ and $f_{\mathrm{T}}$. In this way, the shared completion block provides trainable priors for removed structural components, while the LPE-conditioned structure predictor maps these shared priors to layer-specific target components. After training, the shared completion block and structure predictor are removed, so StruJEPA improves compact-subnet training without introducing additional backbone inference overhead. Together, component- and representation-level alignments preserve the structural function and output representation of the full model.

% This structure-masked prediction design provides trainable priors for the structural components removed from compact subnets. The shared completion block captures common missing-structure patterns, while the LPE-conditioned structure predictor maps them to layer-specific target components. With component-level and representation-level alignment, compact subnets are guided to preserve both the structural function and output representation of the full model.

\subsection{Elastic Transformer}\label{subsec:elastic_transformer}

We use a Transformer encoder to instantiate the structural masking process in StruJEPA. Consider an encoder with $L$ layers, hidden dimension $D$, $H$ attention heads, and FFN hidden dimension $D_{\mathrm{ff}}$. StruJEPA constructs elastic subnets by applying width masking and depth masking to this encoder.
\begin{figure}[t]
    \centering
    \includegraphics[width=.97\linewidth]{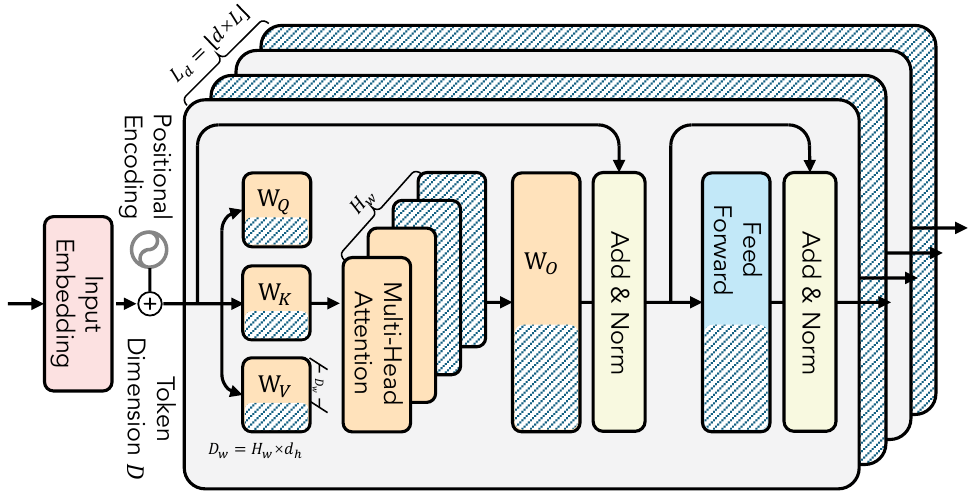}
    \caption{Elastic Transformer encoder with structural masking in StruJEPA.}
    \label{fig:ET}
\end{figure}
\subsubsection{Width Masking}

Width masking reduces the active channel dimension of each Transformer layer. Given a width multiplier $w \in (0,1]$, StruJEPA retains the first portion of attention heads and FFN hidden channels, as illustrated in Fig.~\ref{fig:ET}. The number of retained attention heads and the corresponding attention dimension are defined as
\begin{equation}
H_w =
\max\left\{
1,
\left\lfloor wH+\frac{1}{2}\right\rfloor
\right\},
D_w = H_w d_h,
d_h=\frac{D}{H},
\label{eq:width_masking}
\end{equation}
where $\lfloor \cdot \rfloor$ denotes the floor operation.

For the self-attention module in the $\ell$-th layer, width masking is implemented by slicing the query, key, and value projection matrices along the output channels
\begin{equation}
\begin{aligned}
&\mathbf{W}_{Q,w}^{(\ell)}, \mathbf{W}_{K,w}^{(\ell)}, \mathbf{W}_{V,w}^{(\ell)}  =\\ &\mathbf{W}_{Q}^{(\ell)}[:, 1:D_w], \mathbf{W}_{K}^{(\ell)}[:, 1:D_w], \mathbf{W}_{V}^{(\ell)}[:, 1:D_w],
\end{aligned}
\end{equation}
The output projection is sliced along input channels
\begin{align}
\mathbf{W}_{O,w}^{(\ell)}=
\mathbf{W}_{O}^{(\ell)}[1:D_w,:].
\end{align}

Thus, only the retained attention heads participate in the forward computation, while the removed heads are treated as width-masked structural components.

Width masking is also applied to the FFN module. The retained FFN hidden dimension is defined as
\begin{align}
% D_{\mathrm{ff},w} = \lfloor wD_{\mathrm{ff}} \rfloor.
D_{\mathrm{ff},w}
=
\max\left\{
1,
\left\lfloor wD_{\mathrm{ff}}+\frac{1}{2}\right\rfloor
\right\},
\end{align}

The corresponding FFN parameters are obtained by
\begin{align}
\mathbf{W}_{1,w}^{(\ell)} &= \mathbf{W}_{1}^{(\ell)}[:, 1:D_{\mathrm{ff},w}], \quad
\mathbf{b}_{1,w}^{(\ell)} = \mathbf{b}_{1}^{(\ell)}[1:D_{\mathrm{ff},w}], \\
\mathbf{W}_{2,w}^{(\ell)} &= \mathbf{W}_{2}^{(\ell)}[1:D_{\mathrm{ff},w}, :], \quad
\mathbf{b}_{2,w}^{(\ell)} = \mathbf{b}_{2}^{(\ell)}.
\end{align}

Thus, width masking reduces the active Transformer width, while the shared completion block represents the removed attention heads and FFN channels.

\subsubsection{Depth Masking}

Depth masking controls the number of active Transformer layers. Given a depth multiplier $d \in (0,1]$, the number of retained layers is
\begin{align}
% L_d = \lfloor dL \rfloor.
L_d
=
\max\left\{
1,
\left\lfloor dL+\frac{1}{2}\right\rfloor
\right\}.
\end{align}
A prefix-based strategy that keeps only the first $L_d$ layers may discard deeper semantic transformations. To avoid this issue, StruJEPA uniformly selects active layers over the full encoder depth. The active layer index set is defined as
\begin{align}
\mathcal{I}_d = \left\{i_0,i_1,\ldots,i_{L_d-1}\right\},
\end{align}
where
\begin{align}
i_k =
\max \left(
0,
\left\lfloor
\frac{(k+1)L}{L_d}
\right\rfloor
-1
\right),
k=0,1,\ldots,L_d-1.
\end{align}
This rule distributes the retained layers across early, intermediate, and late depths, and always preserves the final encoder layer. Therefore, the subnet avoids degenerating into a shallow prefix network and better maintains semantic consistency with the full-model representation.

\subsection{Layer Position Embedding}\label{subsec:lpe}

\begin{figure}[t]
    \centering
    \includegraphics[width=.97\linewidth]{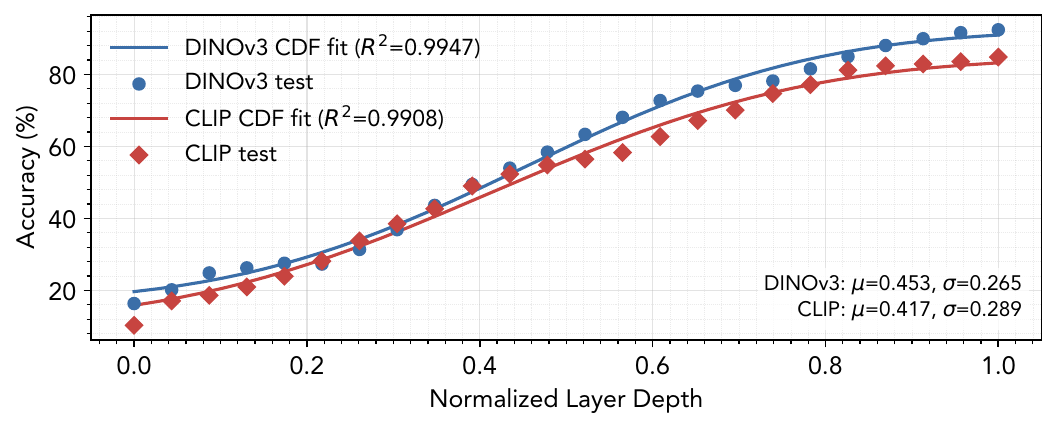}
    \caption{Layer-wise performance profiles and Gaussian CDF fitting for DINOv3 ViT-L/16~\cite{simeoni2025dinov3} and CLIP ViT-L/14~\cite{radford2021learning}.}
    \label{fig:LPE}
\end{figure}

In StruJEPA, the missing structural components at different layers are represented by a shared trainable completion block. This design is analogous to the learnable mask token in JEPA. In JEPA, the same mask token is used for different masked positions, and positional embeddings are added to distinguish their spatial locations. Similarly, in StruJEPA, the shared completion block is reused across different network layers. Therefore, the predictor needs additional layer-wise information to distinguish the structural characteristics of different depths.

To this end, we introduce LPE to provide explicit depth-aware information for the structure predictor. The purpose of the LPE is to help the predictor distinguish masked structural components from different encoder layers. Without the LPE, the same shared completion block and the same predictor are applied across layers without explicit depth information, which may make the reconstruction ambiguous because shallow and deep layers usually play different functional roles.

Different from conventional learnable positional embeddings, the proposed LPE is derived from the empirical layer-wise performance profile of a well-trained model. Specifically, we first evaluate the performance contribution of different encoder layers. Based on the observed layer-performance profile, we fit a Gaussian cumulative distribution function (CDF) to describe the progressive change of representation capability along the network depth as shown in Fig.~\ref{fig:LPE}. For the $\ell$-th layer, we first define its normalized depth position as
\begin{align}
d_\ell = \frac{\ell-1}{L-1},
\quad
\ell = 1,2,\ldots,L,
\end{align}
where $L$ is the total number of encoder layers. The scalar layer position value is then computed as
\begin{align}
p_\ell
=
\Phi
\left(
\frac{d_\ell-\mu}{\sigma}
\right),
\quad
\ell = 1,2,\ldots,L,
\end{align}
where $\Phi(\cdot)$ denotes the standard Gaussian CDF. The parameters $\mu$ and $\sigma$ are obtained by fitting the empirical layer-wise performance curve.

The LPE is added to the shared completion block and jointly fed into the predictor, as detailed in the following section. In this way, the shared completion block captures common patterns of missing structural components. The LPE provides layer-dependent depth information. With this LPE-based conditioning, the structure predictor learns a depth-aware structural completion function without modifying the shared completion parameters themselves.

\subsection{Training Process}\label{subsec:training_process}

StruJEPA realizes structure-masked predictive learning through two objectives. The first objective is to reduce the representation gap between compact subnets and the full model. A subnet is expected to produce representations consistent with those of the full model. The second objective is to maintain compatibility among different subnets. Since different subnets share overlapping parameters within the same elastic backbone, the representations produced by compact subnets should not only support their own inference, but also remain compatible across deeper or wider configurations. Thus, improving a compact subnet should not adversely affect larger subnets during shared training. To this end, StruJEPA follows a two-stage training process. The first stage transfers structural knowledge to subnets, and the second stage improves the independent inference capability of each subnet.

Let $\theta$ denote the parameters of the elastic context encoder formulated as $f_\mathrm{MC}^\theta$. It is initialized from the well-trained full model viewed as the target encoder $f_{\mathrm{T}}$. Let $\bar{\theta}$ denote the parameters of the target encoder formulated as $f_\mathrm{T}^{\bar{\theta}}$. The target encoder is initialized as a copy of $f_\mathrm{MC}^\theta$ and is updated by exponential moving average (EMA). Let $\mathbf{B}_{\psi}$ denote the shared trainable completion block parameterized by ${\psi}$, and let ${\phi}$ denote the parameters of the structure predictor formulated as $f_\mathrm{P}^\phi$. The parameters $\theta$, $\psi$, and $\phi$ are optimized during the structure-completion warmup stage. During elastic task fine-tuning, only $\theta$ is optimized. During inference, only $f_\mathrm{MC}^\theta$ is retained, while the shared completion block $\mathbf{B}_{\psi}$ and the structure predictor $f_\mathrm{P}^\phi$ are discarded.

\subsubsection{Structure-Completion Warmup}

The first stage transfers structural knowledge from the full model to the shared completion block and structure predictor, focusing on structural completion under width masking. Only width-masked subnets are sampled in this stage, while the full depth is retained. This design isolates the missing width components and avoids interference from depth skipping. For a width multiplier $w<1$, the sampled subnet is denoted as $f_\mathrm{MC}^{\theta}(\cdot \mid w,1)$.

For each masked structural component at layer $\ell$, we construct a completed structural matrix by combining the subnet active part with the part from the shared completion block. Let $\mathbf{S}_{\ell}$ denote a structural matrix in the target encoder, such as an attention projection matrix or an FFN weight matrix. Under width multiplier $w$, this matrix is divided into an active part $\mathbf{S}^{\mathrm{act}}_{\ell,w}$ and a missing part $\mathbf{S}^{\mathrm{miss}}_{\ell,w}$. The shared completion block provides a shared matrix component $\mathbf{M}^{\mathrm{sh}}_{\ell,w}$ for the missing part. A completed structural matrix is formed as
\begin{align}
\widetilde{\mathbf{S}}_{\ell,w}
=
\mathrm{Merge}
\left(
\mathbf{S}^{\mathrm{act}}_{\ell,w},
\mathbf{M}^{\mathrm{sh}}_{\ell,w}
\right),
\end{align}
where $\mathrm{Merge}(\cdot)$ keeps the active subnet parameters and fills the missing positions with the shared completion parameters.

The LPE value $p_{\ell}$ provides depth-aware information for the predictor. To match the shape of the completed structural matrix, $p_{\ell}$ is expanded to a matrix $\mathbf{P}_{\ell,w}$ with the same size as $\widetilde{\mathbf{S}}_{\ell,w}$. The input to the structure predictor is then given by
\begin{align}
\mathbf{X}_{\ell,w}
=
\widetilde{\mathbf{S}}_{\ell,w}
+
\mathbf{P}_{\ell,w}.
\end{align}

The predictor estimates the target structural matrix as
\begin{align}
\widehat{\mathbf{S}}_{\ell,w}
=
f_{\mathrm{P}}^{\phi}
\left(
\mathbf{X}_{\ell,w}
\right).
\end{align}

Only the predicted entries corresponding to missing structural positions are used for structural supervision. Let $\mathbf{M}_{w}$ be the binary mask of the missing positions under multiplier $w$, where entries equal to one indicate the removed structural components. The predicted missing component is obtained by $\widehat{\mathbf{S}}^{\mathrm{miss}}_{\ell,w}
=
\mathbf{M}_{w}
\odot
\widehat{\mathbf{S}}_{\ell,w}$, where $\odot$ denotes element-wise multiplication. The structural completion loss is defined as
% \begin{align}
% \widehat{\mathbf{S}}^{\mathrm{miss}}_{\ell,w}
% =
% \mathbf{M}_{w}
% \odot
% \widehat{\mathbf{S}}_{\ell,w},
% \end{align}
\begin{align}
\mathcal{L}_{\mathrm{str}}(w)
=
\frac{1}{|\mathcal{C}_{w}|}
\sum_{\ell\in\mathcal{C}_{w}}
\left\|
\mathbf{M}_{w}
\odot
\left(
\widehat{\mathbf{S}}_{\ell,w}
-
\mathrm{sg}
\left(
\mathbf{S}_{\ell}
\right)
\right)
\right\|_{2}^{2},
\end{align}
where $\mathcal{C}_{w}$ denotes structural matrices to be completed under width multiplier $w$. $\mathrm{sg}(\cdot)$ denotes the stop-gradient operation.

The completion loss supervises the predicted weight matrices only at removed width positions. However, matching missing weights alone may not guarantee that the completed subnet preserves the functional behavior of the full model. 

To encourage functional consistency, we align intermediate residual features of the completed subnet with those of target encoder. Here, the completed subnet is obtained by inserting shared completion components into width-masked positions.

Let $\widetilde{\mathbf{r}}^{(\ell)}_{\mathrm{attn},w}$ and
$\widetilde{\mathbf{r}}^{(\ell)}_{\mathrm{ffn},w}$ denote the attention and FFN residual features of the completed subnet under width multiplier $w$. Let
$\mathbf{r}^{(\ell)}_{\mathrm{attn,T}}$ and
$\mathbf{r}^{(\ell)}_{\mathrm{ffn,T}}$ denote the corresponding residual features of the target encoder. The attention and FFN alignment losses are defined as
\begin{align}
\mathcal{L}_{\mathrm{attn}}(w)
&=
\frac{1}{L}
\sum_{\ell=1}^{L}
\left\|
\widetilde{\mathbf{r}}^{(\ell)}_{\mathrm{attn},w}
-
\mathrm{sg}
\left(
\mathbf{r}^{(\ell)}_{\mathrm{attn,T}}
\right)
\right\|_{2}^{2},\\
\mathcal{L}_{\mathrm{ffn}}(w)
&=
\frac{1}{L}
\sum_{\ell=1}^{L}
\left\|
\widetilde{\mathbf{r}}^{(\ell)}_{\mathrm{ffn},w}
-
\mathrm{sg}
\left(
\mathbf{r}^{(\ell)}_{\mathrm{ffn,T}}
\right)
\right\|_{2}^{2}.
\end{align}

The overall warmup objective is defined as
\begin{align}
\mathcal{L}_{\mathrm{warm}}
=
\frac{1}{|\mathcal{W}^{-}|}
\sum_{w\in\mathcal{W}^{-}}
\Big(
&
\lambda_{\mathrm{str}}
\mathcal{L}_{\mathrm{str}}(w)
+
\lambda_{\mathrm{attn}}
\mathcal{L}_{\mathrm{attn}}(w)
\nonumber\\
&
+
\lambda_{\mathrm{ffn}}
\mathcal{L}_{\mathrm{ffn}}(w)
\Big),
\end{align}
where $\mathcal{W}$ is the candidate width-multiplier set, and
$\mathcal{W}^{-}=\{w\in\mathcal{W}\mid w<1\}$ contains all non-full-width configurations. In this stage, the elastic encoder, the shared completion block, and the structure predictor are jointly optimized:
\begin{align}
\theta,\psi,\phi
\leftarrow
\arg\min_{\theta,\psi,\phi}
\mathcal{L}_{\mathrm{warm}} .
\end{align}

Through the structural completion loss, the predictor learns to infer the removed weight components from the completed structural matrix. Since the prediction is supervised only at the masked positions, the active subnet parameters remain the reference context for completing the missing structure. The residual alignment losses further constrain the completed subnet at the functional level. As a result, the warmup stage transfers structural knowledge from the full model to the elastic encoder, the shared completion block, and the predictor. It reduces the gap between narrow subnets and the full model, and encourages compact representations to remain useful for subsequent layers. This improves the compatibility between smaller and larger subnets.

\subsubsection{Elastic Task Fine-Tuning}

After the structure-completion warmup, the shared completion block and the structure predictor are removed from the forward computation. The second stage directly fine-tunes the elastic encoder with the task loss. Both width and depth masking are enabled in this stage. 

For training sample $x$ with label $y$ and subnet specified by the multiplier pair $(w,d)$, the subnet prediction is obtained as
\begin{align}
\mathbf{y}_{w,d}
=
f_\mathrm{MC}^{\theta}(\mathbf{x}\mid w,d).
\end{align}

The subnet is optimized by the supervised task loss
\begin{align}
\mathcal{L}_{\mathrm{sub}}(w,d)
=
\mathcal{L}_{\mathrm{sup}}
\left(
\mathbf{y}_{w,d},
\mathbf{y}
\right).
\end{align}

This objective improves the independent inference capability of each subnet under its actual deployment configuration.

The candidate subnet set is defined as
\begin{align}
\mathcal{S}
=
\{(w,d)\mid w\in\mathcal{W}, d\in\mathcal{D}\}.
\end{align}

The fine-tuning objective is then given by
\begin{align}
\mathcal{L}_{\mathrm{final}}
=
\frac{1}{|\mathcal{S}|}
\sum_{\substack{(w,d)\in\mathcal{S}}}
\mathcal{L}_{\mathrm{sub}}(w,d).
\end{align}

Only elastic encoder parameters are updated in this stage:
\begin{align}
\theta
\leftarrow
\arg\min_{\theta}
\mathcal{L}_{\mathrm{final}}.
\end{align}

The elastic task fine-tuning stage trains all subnets with a shared task head and backbone parameters. Therefore, each subnet learns to perform the target task without relying on the auxiliary completion block or structure predictor. Since different subnets are instantiated from the same elastic encoder and share overlapping parameters, shared training also encourages their representations to remain compatible across subnet scales. In this way, compact subnets can support independent inference, while the shared backbone remains effective across deeper or wider configurations.

Together, the two stages provide a principled transition from structural prior learning to deployment-ready elastic inference. The warmup stage learns structural priors for the removed width components and transfers structural knowledge from the full model to the elastic model. The elastic task fine-tuning stage removes all auxiliary modules and optimizes the elastic encoder under multiple width--depth configurations using only the task loss. Consequently, StruJEPA enables compact subnets to better preserve representation quality and task performance despite the structural functions removed by aggressive width--depth compression, thus addressing \textbf{Challenge 1}.

\section{Online Calibration-Based Budget-Aware Subnet Deployment}\label{policy}
\label{subsec:calibration_budget_deployment}

After the two-stage training process, the completion block and the structure predictor are removed, and only the trained elastic backbone is retained for deployment. For subnet $s$, $\mathcal{C}_{\mathrm{sub}}(s)$ denotes its profiled inference cost, and $\mathcal{C}_{\mathrm{lookup}}$ denotes the online cost of retrieving a subnet configuration from the deployment policy. The total request-path deployment cost is
\begin{equation}
\label{eq:total_deployment_cost}
\mathcal{C}_{\mathrm{total}}(s)
=
\mathcal{C}_{\mathrm{lookup}}
+
\mathcal{C}_{\mathrm{sub}}(s).
\end{equation}

To adapt the deployment policy to time-varying data, we maintain an online calibration set $\mathcal{D}_{\mathrm{cal}}^{(k)}=\{(x_i,\widetilde{y}_i)\}_{i=1}^{N_{\mathrm{cal}}^{(k)}}$ at update round $k$, where $x_i$ is a previously served input, $\widetilde{y}_i$ is the supervision obtained after serving that input, and $N_{\mathrm{cal}}^{(k)}$ is the current number of retained calibration samples. The delayed supervision may be an exact target that becomes available after inference or a deployment-available proxy target when the exact target cannot be observed.

\begin{table*}[t]
    \centering
    \caption{Backbone architectures and elastic inference baseline configurations.}
    \label{tab:backbones}
    \renewcommand{\arraystretch}{0.95}
    \setlength{\tabcolsep}{4.5pt}
    \resizebox{\textwidth}{!}{
    \begin{tabular}{lccccclll}
        \toprule
        Backbone & Depth $L$ & Hidden $D$ & Heads &
        FFN $D_{\mathrm{ff}}$ & Params. & Method & Width set $W$ & Depth set $D$ \\
        \midrule

        \multirow{2}{*}{\begin{tabular}[c]{@{}l@{}}AdaFortiTran~\cite{guler2025adafortitran}\\ \emph{PHY channel estimation}\end{tabular}}
        & \multirow{2}{*}{6}
        & \multirow{2}{*}{32}
        & \multirow{2}{*}{4}
        & \multirow{2}{*}{64}
        & \multirow{2}{*}{0.287M}
        & OFA~\cite{cai2020once} / DynaBERT~\cite{hou2020dynabert}
        & $\{1,.75,.5,.25,.125\}$
        & $\{1,.5,\frac{1}{3},\frac{1}{6}\}$ \\
        & & & & & 
        & MatFormer~\cite{devvrit2024matformer}
        & $\{1,.75,.5,.25,.125\}$
        & $\{1\}$ \\
        \midrule

        \multirow{2}{*}{\begin{tabular}[c]{@{}l@{}}Adapted A-MMSE~\cite{ha2025ammse}\\ \emph{PHY channel estimation}\end{tabular}}
        & \multirow{2}{*}{$2_{\mathrm{freq}}+2_{\mathrm{temp}}$}
        & \multirow{2}{*}{64}
        & \multirow{2}{*}{4}
        & \multirow{2}{*}{128}
        & \multirow{2}{*}{2.519M}
        & OFA~\cite{cai2020once} / DynaBERT~\cite{hou2020dynabert}
        & $\{1,.75,.5,.25,.125\}$
        & $\{1,.5,.25\}$ \\
        & & & & &
        & MatFormer~\cite{devvrit2024matformer}
        & $\{1,.75,.5,.25,.125\}$
        & $\{1\}$ \\
        \midrule

        \multirow{2}{*}{\begin{tabular}[c]{@{}l@{}}iTransformer~\cite{liu2023itransformer}\\ \emph{RAN traffic forecasting}\end{tabular}}
        & \multirow{2}{*}{4}
        & \multirow{2}{*}{128}
        & \multirow{2}{*}{8}
        & \multirow{2}{*}{256}
        & \multirow{2}{*}{0.534M}
        & OFA~\cite{cai2020once} / DynaBERT~\cite{hou2020dynabert}
        & $\{1,.75,.5,.25,.125\}$
        & $\{1,.5,.25\}$ \\
        & & & & &
        & MatFormer~\cite{devvrit2024matformer}
        & $\{1,.75,.5,.25,.125\}$
        & $\{1\}$ \\
        \midrule
        
        \multirow{2}{*}{\begin{tabular}[c]{@{}l@{}}BeamFormer~\cite{feng2026beamformer}\\ \emph{Beam management}\end{tabular}}
        & \multirow{2}{*}{8}
        & \multirow{2}{*}{1024}
        & \multirow{2}{*}{8}
        & \multirow{2}{*}{4096}
        & \multirow{2}{*}{176.382M}
        & OFA~\cite{cai2020once} / DynaBERT~\cite{hou2020dynabert}
        & $\{1,.5,.25\}$
        & $\{1,.5,.25\}$ \\
        & & & & &
        & MatFormer~\cite{devvrit2024matformer}
        & $\{1,.5,.25\}$
        & $\{1\}$ \\
        \bottomrule
    \end{tabular}}
\end{table*}

Let $\mathcal{B}^{(k)}=\{(x_i,\widetilde{y}_i)\mid i\in\mathcal{I}_\text{cal}^k\}$ denote the newly completed sample batch at update round $k$, where $\mathcal{I}_{\mathrm{cal}}^{k}$ is the index set of requests completed since the preceding update whose supervision is available
for the $k$-th calibration update. After all samples in $\mathcal{B}^{(k)}$ have been served, the calibration set is updated as
\begin{equation}
\label{eq:online_calibration_update}
\mathcal{D}_{\mathrm{cal}}^{(k+1)}
=
\operatorname{Tail}_{W}
\left(
\mathcal{D}_{\mathrm{cal}}^{(k)}
\cup
\mathcal{B}^{(k)}
\right),
\end{equation}
where $\operatorname{Tail}_{W}(\cdot)$ retains the most recent $W$ completed samples. A finite $W$ implements a sliding calibration window that tracks distribution changes, whereas $W=\infty$ gives cumulative calibration. The initial set $\mathcal{D}_{\mathrm{cal}}^{(0)}$ is constructed from training or held-out validation samples and is used until the first online batch has been completed.

Let $\theta^{*}$ denote the trained parameters of the shared elastic backbone. At update round $k$, the empirical calibration risk of subnet $s$ is defined as
\begin{equation}
\label{eq:online_calibration_subnet_risk}
\widehat{\mathcal{R}}_{\mathrm{cal}}^{(k)}(s)
=
\frac{1}{N_{\mathrm{cal}}^{(k)}}
\sum_{(x_i,\widetilde{y}_i)\in\mathcal{D}_{\mathrm{cal}}^{(k)}}
\mathcal{L}_{\mathrm{sup}}
\left(
f_{\theta^{*}(s)}(x_i),
\widetilde{y}_i
\right),
\end{equation}
where $f_{\theta^{*}(s)}(\cdot)$ is  inference model instantiated by subnet $s$.

The candidate subnets can be replayed on newly completed calibration samples in the background, after which their empirical risks and the budget lookup table are updated. 

Given a runtime budget $\epsilon$, the feasible subnet set is $\mathcal{S}_{\epsilon}
=
\left\{
s\in\mathcal{S}
\;\middle|\;
\mathcal{C}_{\mathrm{total}}(s)\leq\epsilon
\right\}$. The deployment policy at update round $k$ is then defined as
\begin{equation}
\label{eq:online_calibrated_budget_policy}
\pi_{\mathrm{cal}}^{(k)}(\epsilon)
=
\operatorname*{arg\,min}_{s\in\mathcal{S}_{\epsilon}}
\widehat{\mathcal{R}}_{\mathrm{cal}}^{(k)}(s).
\end{equation}

If multiple feasible subnets have the same calibration risk, the subnet with the lower total cost is selected. Because the feasible set changes only when the budget crosses the profiled cost of a candidate subnet, the selected configuration for each cost interval can be recomputed offline after every calibration update and stored in a lookup table.

During update round $k$, let $x_t$ denote the current input and let $\epsilon_t$ denote the currently available budget. The selected subnet $s_t$ and its prediction $\widehat{y}_t$ are obtained as
\begin{equation}
\label{eq:online_budget_deployment}
s_t
=
\pi_{\mathrm{cal}}^{(k)}(\epsilon_t),
\qquad
\widehat{y}_t
=
f_{\theta^{*}(s_t)}(x_t).
\end{equation}

All samples in the current batch are served using the policy constructed before that batch begins. Only after the batch is completed is its delayed supervision added to $\mathcal{D}_{\mathrm{cal}}^{(k+1)}$ and used to construct $\pi_{\mathrm{cal}}^{(k+1)}$. This one-update delay prevents same-batch target leakage and ensures that the current input cannot influence its own subnet selection.

Thus, each request requires only one budget lookup followed by one selected-subnet inference. Calibration-set maintenance, candidate-subnet replay, risk estimation, and lookup-table reconstruction are executed once per completed update batch in the background when constructing the next mapping. This design separates elastic-subnet training from online deployment-policy updating: StruJEPA improves the complete subnet family, while online calibration updates the lightweight budget-to-subnet mapping using previously completed samples, thus addressing \textbf{Challenge 2}.

\section{Experimental Evaluation}

\begin{figure*}[t]
    \centering
    \includegraphics[width=.97\linewidth]{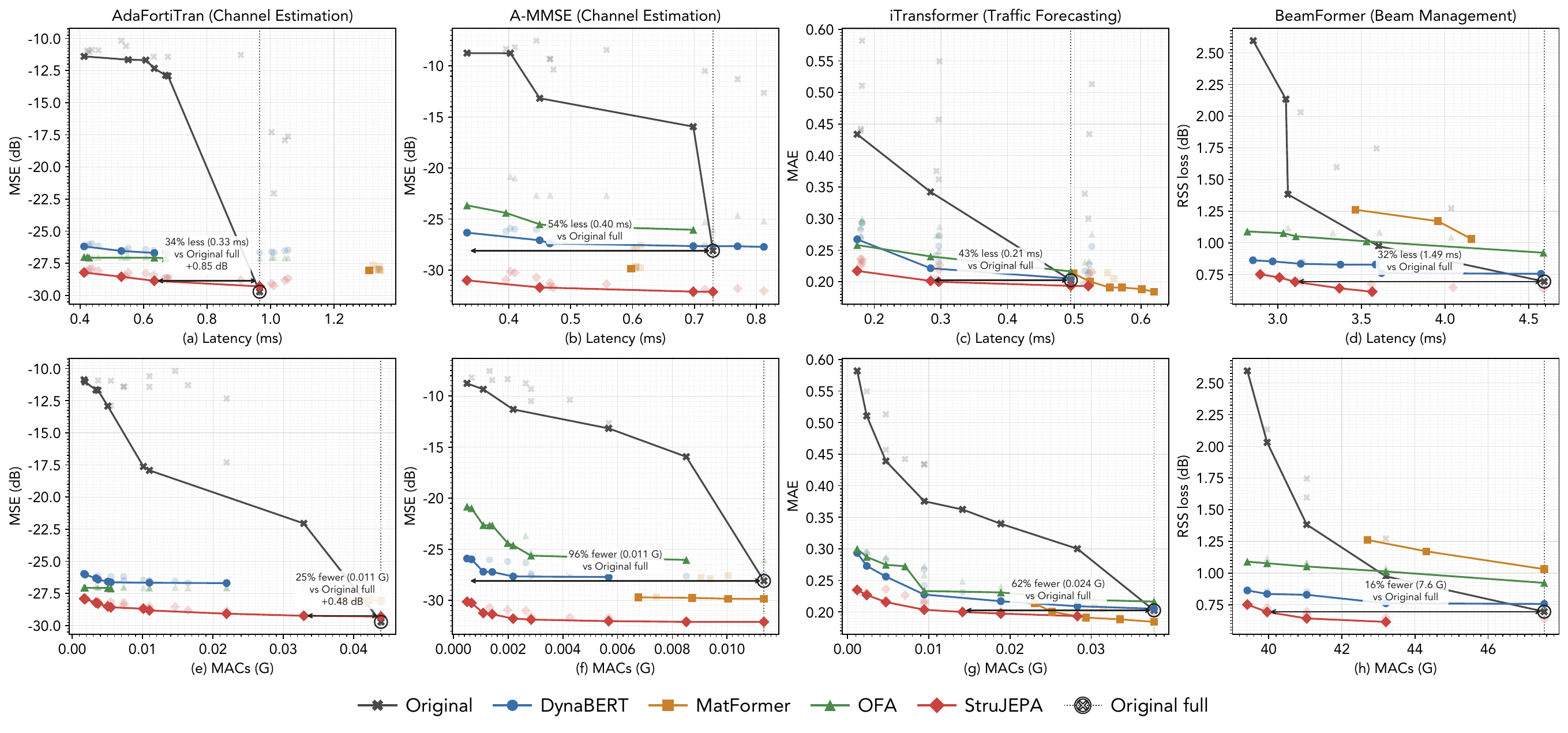}
    \caption{Budget-constrained performance--efficiency comparison across representative AI-RAN tasks. }
    \label{fig:task_pareto}
\end{figure*}

\subsection{Experimental Settings}
\subsubsection{Task Selection}
We evaluate StruJEPA on three representative \emph{AI-RAN} workloads: (i) OFDM channel estimation, (ii) RAN traffic forecasting, and (iii) beam management. These tasks cover both fine-grained signal-level estimation and long-horizon network-level prediction scenarios.

\subsubsection{Baseline Selection}

\begin{itemize}
    \item Task-Specific Backbones: StruJEPA is employed on several task-specific backbones, including adapted A-MMSE~\cite{ha2025ammse} and AdaFortiTran~\cite{guler2025adafortitran} for physical layer channel estimation, iTransformer~\cite{liu2023itransformer} for RAN traffic forecasting, and BeamFormer~\cite{feng2026beamformer} for beam management.

    \item StruJEPA is compared with the original elastic baseline, OFA~\cite{cai2020once}, DynaBERT~\cite{hou2020dynabert}, and MatFormer~\cite{devvrit2024matformer}. OFA follows progressive full-model, depth-only, and joint width--depth training; DynaBERT applies width and depth distillation; and MatFormer is retained as a width-elastic baseline following its original design. The evaluated width and depth sets are listed in Table~\ref{tab:backbones}. 

    \item Deployment Policies: All policies select from the same trained StruJEPA subnet family. 1) Oracle: Select the sample-optimal feasible subnet using current target and serve only as a non-deployable upper bound. 2) Largest Feasible: Use the largest subnet satisfying the budget. 3) Hard Label: Classify each input into a subnet directly. 4) Static Calibration: Fix the budget-to-subnet mapping using the initial calibration set. We further adapt the learning-based sample-wise selection rules of the double-headed gate in 5) DS-Net \cite{li2021dynamic}, 6) BlockDrop \cite{wu2018blockdrop}, 7) DeeBERT \cite{xin2020deebert}, and 8) BERxiT \cite{xin2021berxit} to our subnet action space. These variants transfer original gating or exiting principles rather than directly reproducing their original tasks and backbones. For latency-constrained deployment, the measured policy latency is included in the total request-path cost.
\end{itemize}

\subsubsection{Datasets}
For OFDM channel estimation, the dataset is generated using a MATLAB-based OFDM simulator with 120 subcarriers and 14 OFDM symbols per frame. The channel follows the TDL-A model, and frequency-domain pilots are inserted every three subcarriers, with pilot-bearing OFDM symbols located at the 3rd and 12th symbols. For RAN traffic forecasting, we use the Telecom Italia Milan dataset~\cite{Barlacchi2015}, where hourly Internet traffic is aggregated for the 32 most active cells from November to December 2013. For beam management, we use the BeamFormer Ray-Tracing Channel Dataset~\cite{beamdataset}, which provides ray-tracing-based MIMO CSI data for a 28 GHz home-office scenario with a 16$\times$16 transmit array and a 2$\times$1 receive array, supporting learning-based beam selection and beam steering evaluation.

% \subsection{Experimental Results}
\subsection{Elastic Inference Performance and Scalability}

% \begin{table*}[t]
% \centering
% \caption{Average performance of ablation study.}
% \label{tab:ablation}
% \begin{tabular}{lcccc}
% \toprule
% Method & AdaFortiTran $\downarrow$ & A-MMSE $\downarrow$& iTransformer $\downarrow$& BeamFormer $\downarrow$\\
% \midrule
% StruJEPA 
% & \textbf{-28.55}
% & \textbf{-31.37}
% & \textbf{0.2140}
% & \textbf{0.6767} \\

% StruJEPA w/o LPE 
% & -28.37 {\small (+0.18)}
% & -30.27 {\small (+1.10)}
% & 0.2341 {\small (+0.0201)}
% & 0.6924 {\small (+0.0157)} \\

% StruJEPA w/o structural completion 
% & -27.08 {\small (+1.47)}
% & -29.81 {\small (+1.56)}
% & 0.2311 {\small (+0.0171)}
% & 0.7843 {\small (+0.1076)} \\

% \bottomrule
% \end{tabular}
% \end{table*}

\subsubsection{Performance--Efficiency Pareto-Front Analysis}

Fig.~\ref{fig:task_pareto} presents the performance--efficiency Pareto fronts for four representative backbones. The first row reports single-sample inference latency versus task performance, while the second row reports multiply--accumulate operations (MACs) versus task performance. The four columns correspond to the AdaFortiTran, A-MMSE, iTransformer, and BeamFormer backbones, respectively. The vertical axes show the mean squared error (MSE) for channel estimation, mean absolute error (MAE) for traffic forecasting, and received-signal-strength (RSS) loss for beam management. Lower values are better in all cases. 

Across the four backbones, StruJEPA generally shifts the Pareto front toward the lower-left region relative to the original elastic baseline, DynaBERT, OFA, and MatFormer. The A-MMSE backbone provides a representative example. At the lowest latency point of $0.332$~ms, StruJEPA achieves an MSE of $-31.00$~dB, compared with $-8.75$~dB for the original elastic baseline, $-26.33$~dB for DynaBERT, and $-23.66$~dB for OFA. MatFormer has no operating point in this latency region; its Pareto front begins at $0.597$~ms with an MSE of $-29.86$~dB. StruJEPA therefore achieves $1.14$~dB lower MSE while reducing latency by at least $44\%$ relative to MatFormer. A similar relationship holds for computation cost. At $0.000497$~G MACs, StruJEPA obtains $-30.14$~dB, whereas the original elastic baseline, DynaBERT, and OFA obtain $-8.76$~dB, $-25.91$~dB, and $-20.83$~dB, respectively. The MatFormer front starts at $0.00676$~G with $-29.70$~dB and requires approximately $0.01135$~G to reach $-29.86$~dB. Thus, StruJEPA achieves better performance with at least $95.6\%$ fewer MACs. The AdaFortiTran, iTransformer, and BeamFormer results exhibit the same overall trend: StruJEPA remains below the original, DynaBERT, and OFA fronts throughout most of the compressed region, while extending substantially farther into the low-resource region than the width-only MatFormer baseline.

Aggressive subnet compression removes not only parameters but also structural functions in attention heads, FFN channels, and intermediate layers. Conventional supervision and distillation constrain compact-subnet outputs but treat each subnet as a complete model, leaving the representation gap unexplained, especially at narrow and shallow low-resource operating points. StruJEPA addresses this gap by using the active width slice as structural context and predicting masked width components during structure-completion warmup. A shared completion block captures missing-structure patterns, while the layer-position embedding (LPE) assigns layer-specific meanings to structurally similar masks. Structural-completion and residual-alignment losses transfer missing-structure information into the retained parameters. After warmup, the auxiliary modules are removed and the backbone is jointly fine-tuned across the full width--depth configuration set. Uniform depth selection preserves transformations across encoder stages, while shared fine-tuning maintains compatibility among different subnet scales. Thus, StruJEPA improves task performance without changing subnet architecture, MAC count, or inference graph, moving the Pareto operating point downward at nearly the same resource coordinate.

\begin{table}[t]
\centering
\caption{Average performance of ablation study.}
\label{tab:ablation}
\scriptsize
\setlength{\tabcolsep}{2.5pt}
\renewcommand{\arraystretch}{1.08}
\begin{tabular}{lcccc}
\toprule
Method
& \shortstack{AdaFortiTran $\downarrow$}
& \shortstack{A-MMSE $\downarrow$}
& \shortstack{iTransformer $\downarrow$}
& \shortstack{BeamFormer $\downarrow$} \\
\midrule

StruJEPA
& \textbf{-28.55}
& \textbf{-31.37}
& \textbf{0.2140}
& \textbf{0.6767} \\

\shortstack[l]{w/o LPE}
& -28.37
& -30.27
& 0.2341
& 0.6924 \\

\shortstack[l]{w/o completion}
& -27.08
& -29.81
& 0.2311
& 0.7843 \\

\shortstack[l]{w/o two-stage training }
& -27.82
& -30.52
& 0.2323
& 0.7624 \\

\bottomrule
\end{tabular}
\end{table}

\begin{figure*}[t]
    \centering
    \includegraphics[width=.97\linewidth]{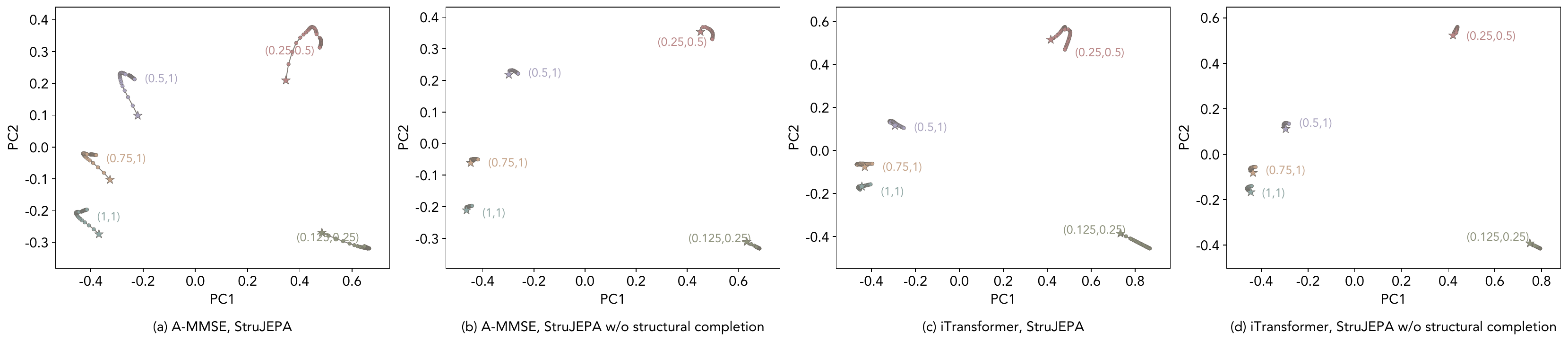}
    \caption{PCA and visualization of A-MMSE and iTransformer subnet weight-space trajectories.}
    \label{fig:PCA}
\end{figure*}

\subsubsection{Ablation Study}
\begin{figure*}[t]
    \centering
    \includegraphics[width=.97\linewidth]{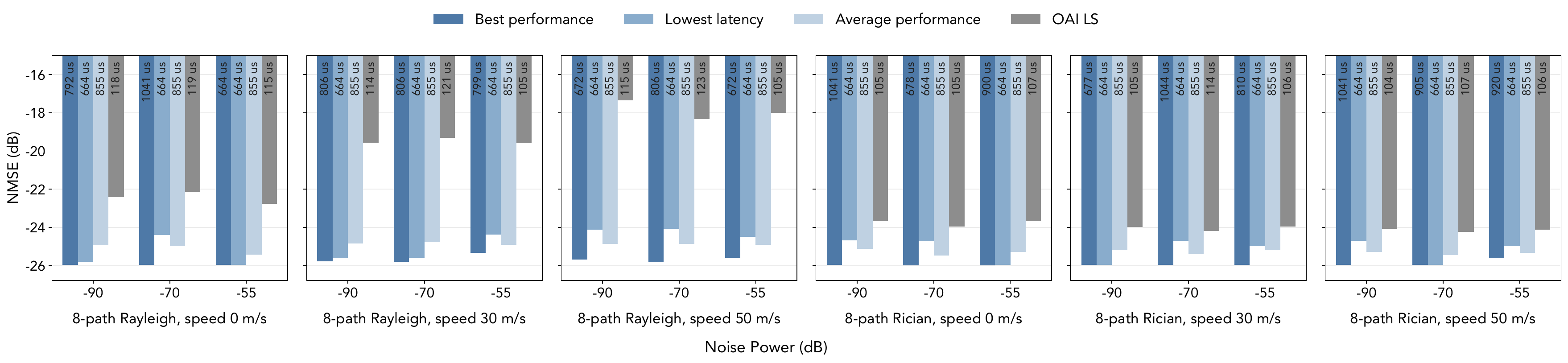}
    \caption{Online OAI RFsim evaluation of StruJEPA under 8-path Rayleigh and 8-path Rician channels.}
    \label{fig:oai_rfsim}
\end{figure*}

Table~\ref{tab:ablation} summarizes the average ablation performance. The full StruJEPA consistently achieves the best results, while removing LPE or structural completion or combining all losses in a single stage degrades performance on all tasks. In particular, removing LPE leads to degradation on A-MMSE and iTransformer, indicating that layer-position information is important for distinguishing missing components from different depths. Removing structural completion causes larger performance drops on most benchmarks, especially on AdaFortiTran, A-MMSE, and BeamFormer, where the compact subnets suffer more from missing structural parameters. The inferior performance of joint training suggests that the task objective interferes with structural-completion learning before structural priors are established. 

% Table~\ref{tab:ablation} summarizes the average ablation performance. The full StruJEPA consistently achieves the best results, while removing either LPE, structural completion, or training by combining all losses in a single stage degrades performance on all tasks. In particular, removing LPE leads to clear degradation on A-MMSE and iTransformer, indicating that layer-position information is important for distinguishing missing components from different depths. Removing structural completion causes larger performance drops on most benchmarks, especially on AdaFortiTran, A-MMSE, and BeamFormer, where the compact subnets suffer more from missing structural parameters. The inferior performance of joint training suggests that the task objective interferes with structural-completion learning before reliable structural priors are established. The two-stage process first stabilizes missing-structure learning and then adapts the deployable subnets to the target task.

These results confirm that the two components play complementary roles. LPE provides depth-aware conditioning for structure-masked prediction, while the structural completion mechanism explicitly models the removed structural components caused by width--depth reduction. Together, they help improve representation consistency across elastic subnets and maintain robust subnet performance under elastic inference. 

To further evaluate the structural completion mechanism, we measure the subspace consistency between the active and missing structural components of elastic subnets. For each subnet, the weight matrix is split into the active part $\mathbf{W}_{\mathrm{act}}$ and the missing part $\mathbf{W}_{\mathrm{miss}}$ according to the current width configuration. We then compute their singular value decomposition (SVD) bases in the same ambient space. Let $\mathbf{B}_{\mathrm{act}}$ and $\mathbf{B}_{\mathrm{miss}}$ denote the principal bases of $\mathbf{W}_{\mathrm{act}}$ and $\mathbf{W}_{\mathrm{miss}}$, respectively, and let $r=\min(\mathrm{rank}(\mathbf{W}_{\mathrm{act}}), \mathrm{rank}(\mathbf{W}_{\mathrm{miss}}))$. 
The subspace distance is defined as

\vspace{-3pt}
{\footnotesize
\begin{equation}
    \begin{aligned} 
    \mathrm{Distance} = 1- \frac{ \left\|\mathbf{B}_{\mathrm{act}}^\top \mathbf{B}_{\mathrm{miss}}\right\|_F^2 }{r},
\end{aligned} 
\end{equation}}

where $\|\cdot\|_F$ denotes the Frobenius norm. This metric is the complement of the average squared cosine overlap between the active and missing subspaces, so a smaller value indicates better subspace alignment. We further compute the missing-subspace coverage to measure how much of $\mathbf{W}_{\mathrm{miss}}$ can be explained by the active subspace. It is computed as 

\begin{table}[t]
    \centering
    \footnotesize
    \caption{Weight-space subspace metrics on A-MMSE and iTransformer.}
    \label{tab:weight_space_internalization}
    \setlength{\tabcolsep}{3pt}
    \renewcommand{\arraystretch}{1.05}
    \begin{tabular}{lcccc}
        \toprule
        \multirow{2}{*}{Method}
        & \multicolumn{2}{c}{A-MMSE}
        & \multicolumn{2}{c}{iTransformer} \\
        \cmidrule(lr){2-3}
        \cmidrule(lr){4-5}
        & Coverage $\uparrow$
        & Distance $\downarrow$
        & Coverage $\uparrow$
        & Distance $\downarrow$ \\
        \midrule
        Original elastic subnet
        & 0.5289 & 0.2059
        & 0.5111 & 0.1835 \\

        StruJEPA w/o warmup
        & 0.5566 & 0.1991
        & 0.5191 & 0.1823 \\

        StruJEPA warmup-only
        & \textbf{0.6250} & \textbf{0.1656}
        & \textbf{0.5354} & \textbf{0.1801} \\
        
        StruJEPA
        & 0.6189 & 0.1727
        & 0.5210 & 0.1820 \\
        \bottomrule
    \end{tabular}
\end{table}

\vspace{-3pt}

{\footnotesize
\begin{equation}
    \begin{aligned} 
    \mathrm{Coverage} = \frac{ \left\| \mathbf{B}_{\mathrm{act}}\mathbf{B}_{\mathrm{act}}^\top \mathbf{W}_{\mathrm{miss}} \right\|_F^2 }{ \left\|\mathbf{W}_{\mathrm{miss}}\right\|_F^2 }, 
\end{aligned} 
\end{equation}}
where the denominator $\|\mathbf{W}_{\mathrm{miss}}\|_F^2$ represents the total structural energy of the removed components, while the numerator $\|\mathbf{B}_{\mathrm{act}}\mathbf{B}_{\mathrm{act}}^\top \mathbf{W}_{\mathrm{miss}}\|_F^2$ represents the portion of this energy that can be projected onto and explained by the active subspace. Therefore, a higher coverage means that the active components retain more information about the removed components, indicating stronger structural redundancy and consistency between the active and missing parts.

\begin{figure}[t]
    \centering
    \includegraphics[width=.97\linewidth]{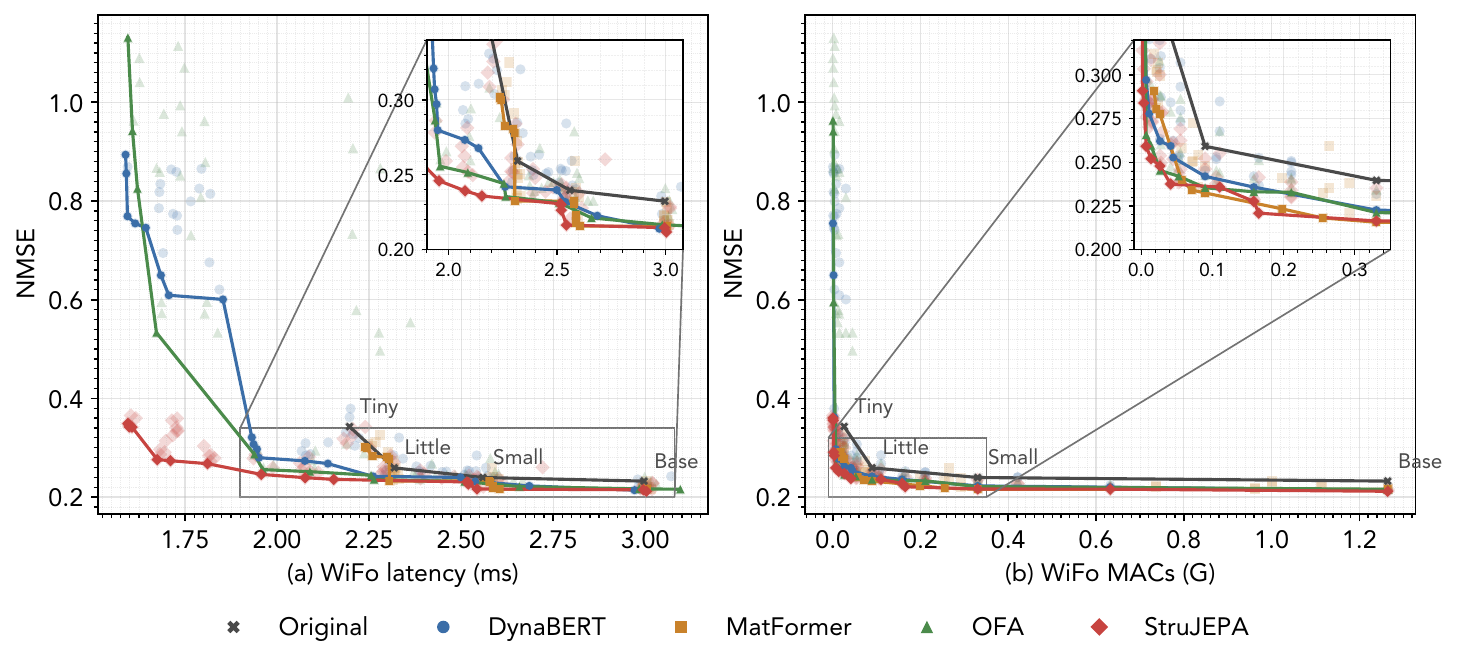}
\caption{Efficiency--performance Pareto fronts for foundation models.}
    \label{fig:foundation_pareto}
\end{figure}

\begin{figure*}[t]
    \centering
    \includegraphics[width=.97\linewidth]{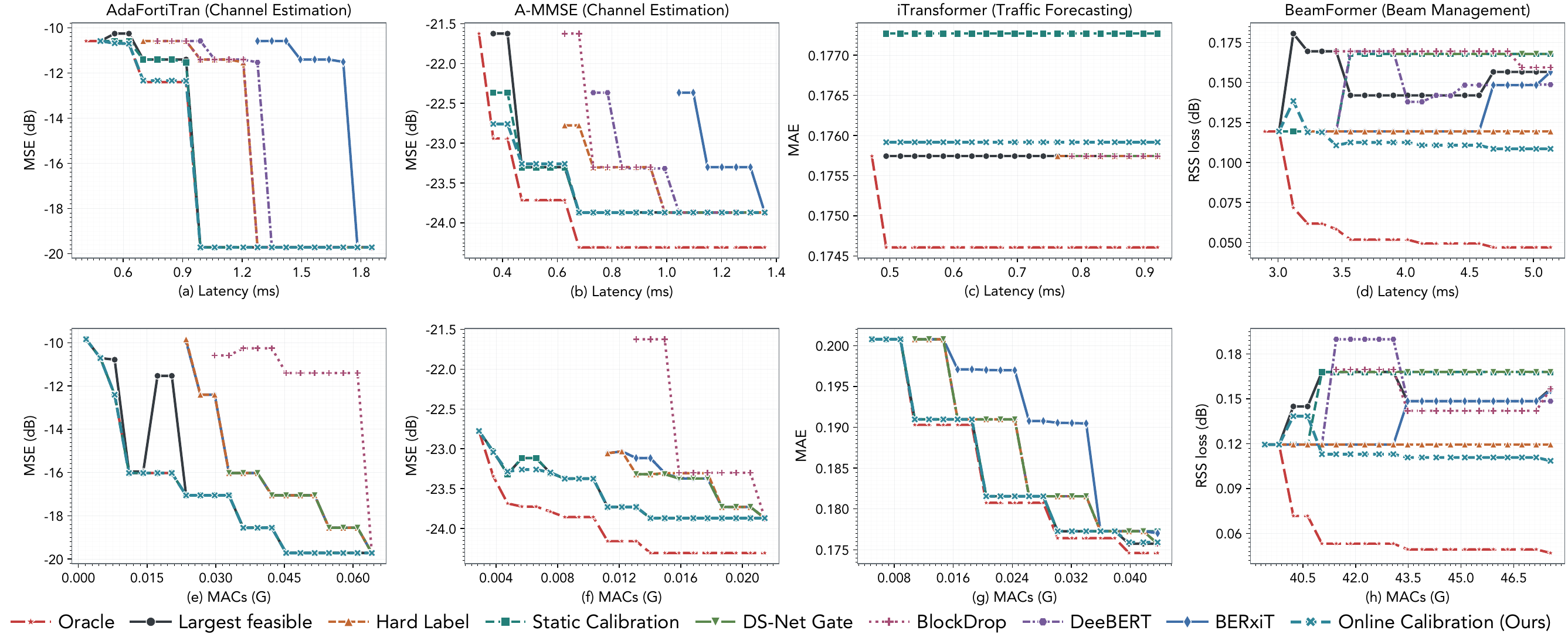}
    \caption{Budget-constrained performance of different subnet deployment policies. }
    \label{fig:deployment_budget}
\end{figure*}

Table~\ref{tab:weight_space_internalization} shows that the proposed structure-completion warmup effectively helps compact subnets internalize the missing structural information on the A-MMSE backbone. Compared with the original elastic subnet, StruJEPA warmup-only increases the missing-subspace coverage from $0.5289$ to $0.6250$ and reduces the subspace distance from $0.2059$ to $0.1656$, indicating that the active subnet components become more capable of explaining and aligning with the removed structural components. In contrast, StruJEPA w/o warmup only achieves a coverage of $0.5566$ and a distance of $0.1991$, showing that the improvement mainly comes from the explicit structure-completion warmup rather than ordinary subnet training. After elastic task fine-tuning, StruJEPA obtains a coverage of $0.6189$ and a distance of $0.1727$, which are slightly worse than warmup-only because this stage directly optimizes the task performance of deployable subnets instead of purely preserving weight-space subspace consistency.

The principal component analysis (PCA) visualizations in Fig.~\ref{fig:PCA} provide complementary views of the A-MMSE and iTransformer subnet weight-space trajectories. With structure-completion warmup, different subnet configurations exhibit clearer separation and more extended trajectories across both backbones, whereas the variant without structural completion remains comparatively localized. These results suggest that StruJEPA not only improves subnet outputs, but also induces more structured weight-space evolution across elastic configurations, consistent with subnets internalizing information about the missing components of full model.

\subsubsection{Online Link Evaluation}

Fig.~\ref{fig:oai_rfsim} evaluates StruJEPA on the OAI RFsim platform under 8-path Rayleigh and Rician channels with different mobility and noise-power settings. The best-performing StruJEPA subnet consistently outperforms the OAI LS baseline, with gains of more than 3 dB in static Rayleigh channels and up to 6 dB under mobility. Although the lowest-latency StruJEPA subnet is slower than LS, it still provides substantially better NMSE, showing the practical performance--latency trade-off enabled by elastic inference.

\subsubsection{Foundation-Model Compression}

For larger-scale models, Fig.~\ref{fig:foundation_pareto} reports the NMSE--latency and NMSE--MAC Pareto fronts of WiFo~\cite{liu2025wifo}, a wireless foundation model for channel prediction, on a heterogeneous CSI dataset with 16 configurations and 160k training samples. StruJEPA shows advantages in the low-resource region. At 1.60~ms latency, StruJEPA-tiny achieves an NMSE of $0.347$, lower than those of DynaBERT ($0.856$) and OFA ($1.131$). Under the smallest MAC budget of $0.00054$~G, it obtains $0.360$ NMSE, compared with $0.755$ and $0.963$ for DynaBERT and OFA, respectively. Larger WiFo variants exhibit the same trend, with StruJEPA-small reaching $0.246$ and $0.216$ NMSE at 1.96~ms and 2.54~ms, while StruJEPA-base achieves $0.212$ at about 3.0~ms, even surpassing the original WiFo-base of $0.232$. These results indicate that the proposed structural completion mechanism remains effective when scaling to foundation-model backbones, especially under aggressive compression where conventional elastic baselines suffer from severe performance degradation.

\subsection{Budget-Aware Subnet Selection}

\subsubsection{Budget-Constrained Deployment Performance}
Fig.~\ref{fig:deployment_budget} compares the task performance of different deployment policies under latency and MAC budgets. For each sample, a policy selects one feasible subnet, and the reported metric is averaged over the test set. The latency results include both subnet inference and policy-selection overhead, whereas the MAC results include the computation of the selected subnet and any neural selector.

The proposed online calibration policy generally provides the best or near-best deployable performance, particularly when the budget admits multiple subnets with different task risks. For example, under a $0.701$~ms AdaFortiTran budget, it achieves $-12.34$~dB MSE, improving the strongest deployable baseline of $-11.40$~dB by $0.94$~dB. Under a $4.01$~ms BeamFormer budget, it obtains an RSS loss of $0.113$~dB, compared with $0.168$~dB for Static Calibration and $0.119$~dB for the strongest sample-wise learned selector.

The differences are partly explained by policy overhead. Largest Feasible, Static Calibration, and the proposed policy require only a lookup of approximately $6\times10^{-5}$~ms, while the neural selectors introduce about $0.28$--$0.80$~ms of additional latency and may therefore exclude otherwise feasible subnets under tight budgets. Beyond this overhead advantage, the proposed policy estimates stable budget-level subnet risks from accumulated supervision on completed samples, avoiding the unstable hard labels required by sample-wise selectors. Its periodic recalibration also tracks distribution changes, unlike Static Calibration. The iTransformer latency curves remain nearly flat because its candidate subnets have similar measured latencies and task performance, leaving limited room for any deployment policy to improve the operating point. 

\subsubsection{Online Calibration Dynamics}

\begin{figure}[t]
    \centering
    \includegraphics[width=.97\linewidth]{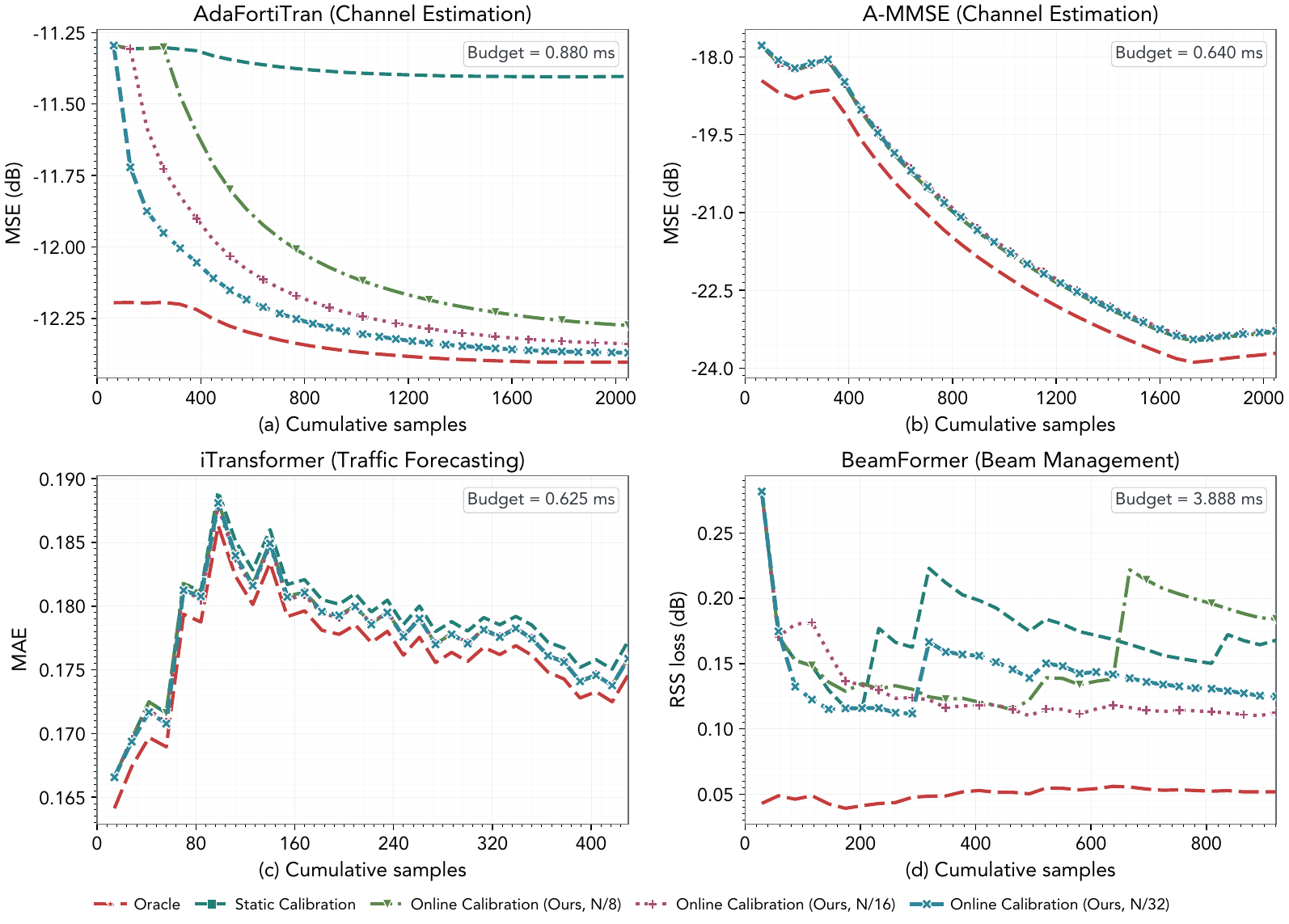}
    \caption{Online calibration performance over successive update rounds under different update batch sizes.}
    \label{fig:calibration_rounds}
\end{figure}

Fig.~\ref{fig:calibration_rounds} evaluates the proposed policy over cumulative samples using update batch sizes of $N/8$, $N/16$, and $N/32$, where
$N$ denotes the number of online evaluation samples. Static Calibration keeps its initial mapping unchanged, while Oracle independently selects the sample-optimal feasible subnet in each evaluation round.

As more completed samples become available, online calibration generally approaches the Oracle while clearly improving over the fixed mapping. On AdaFortiTran, the $N/32$ setting improves from $-11.30$~dB in the first round to $-12.37$~dB in the final round, approaching the Oracle result of $-12.40$~dB and outperforming Static Calibration by $0.97$~dB. On BeamFormer, the $N/16$ setting reduces RSS loss from $0.282$~dB to $0.113$~dB, compared with $0.168$~dB for Static Calibration. The improvements arise because accumulated delayed supervision produces more representative subnet-risk estimates and continuously refreshes the budget-to-subnet mapping.

Smaller update batches generally respond more quickly, whereas larger batches provide smoother but less frequent risk updates; the preferred update granularity is therefore task-dependent. The fluctuations of Static Calibration and Oracle do not imply policy updates: Their selected rules remain fixed or ideal, respectively, but the evaluated test samples naturally change across rounds. This effect is particularly visible on the temporally ordered iTransformer data, where all methods follow the underlying variation of the traffic sequence.

\subsubsection{Sample-Wise Subnet Selection Difficulty}

\begin{figure}[t]
    \centering
    \includegraphics[width=.97\linewidth]{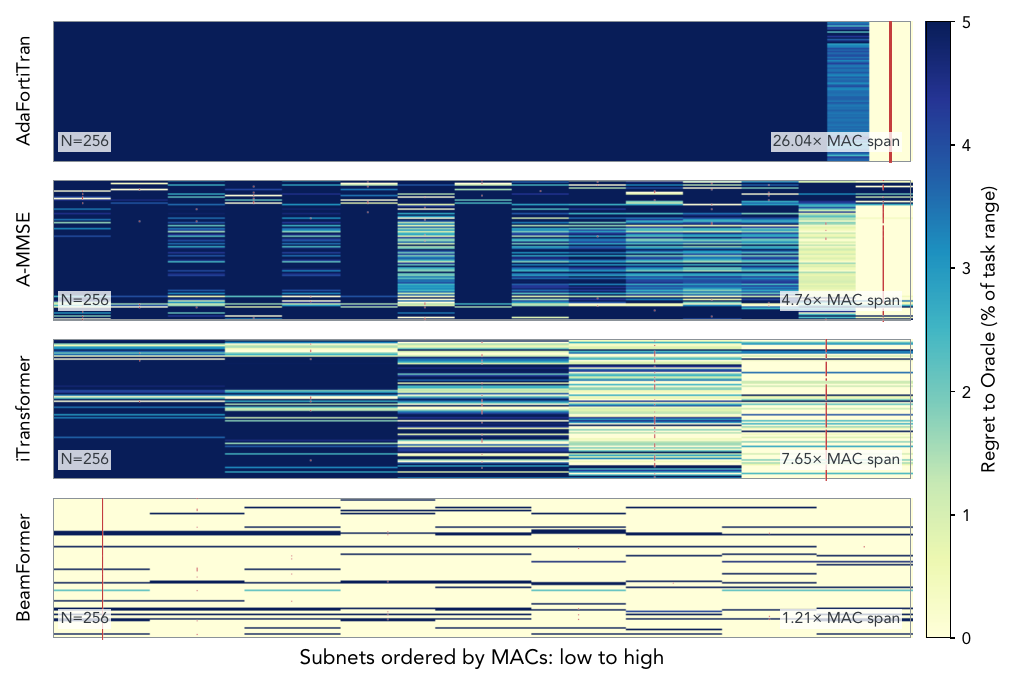}
    \caption{Sample-wise normalized regret of MAC-ordered subnets under the maximum MAC budget. }
    \label{fig:samplewise_regret}
\end{figure}

Fig.~\ref{fig:samplewise_regret} visualizes the difficulty of sample-wise subnet selection under the maximum MAC budget, for which all candidate subnets are feasible. Each heatmap cell corresponds to one sample--subnet pair: The horizontal axis lists candidate subnets in increasing MAC order, while the vertical axis lists evaluation samples in their original order. The color represents normalized regret relative to the sample-wise
Oracle, with lighter cells indicating closer-to-Oracle performance
and darker cells indicating larger performance gaps. For sample $i$ and subnet $s$, the normalized regret is defined as 

{\footnotesize
\begin{equation}
r_{i,s}
=
\frac{
\ell_{i,s}
-
\min_{b\in\mathcal{S}}\ell_{i,b}
}{
Q_{0.95}(\mathcal{L}_{t})
-
Q_{0.05}(\mathcal{L}_{t})
},
\end{equation}}

\noindent where $r_{i,s}$ is the normalized regret of subnet $s$ on sample $i$; $i$ indexes evaluation samples; $\ell_{i,s}$ is the task loss of subnet $s$ on sample $i$; $\mathcal{L}_{t}$ collects the calibration losses of task $t$ over all sample--subnet pairs; and $Q_{p}(\cdot)$ denotes the $p$-quantile.

The heatmaps show that sample-wise subnet selection is weakly identified: Many samples exhibit broad low-regret regions across subnets with substantially different MACs. For BeamFormer, most candidates remain close in performance despite a $1.21\times$ MAC span, while in A-MMSE and iTransformer, the Oracle subnet can change abruptly between adjacent samples despite similar neighboring losses. Thus, small loss perturbations may change hard Oracle labels without a meaningful performance difference. Neural selectors must learn such discontinuous labels from weak margins while incurring additional selection overhead, explaining their limited gains in Fig.~\ref{fig:deployment_budget}. This supports estimating subnet risks from completed samples and selecting a stable budget-level configuration.

\section{Conclusion}

This paper has proposed StruJEPA, a structure-masked predictive learning framework for elastic AI-RAN inference. StruJEPA treats each compact subnet as a structure-masked view of the full model and predicts components removed by width--depth compression. A shared completion block and an LPE-conditioned structure predictor are optimized through structure-completion warmup, followed by elastic task fine-tuning. After training, these auxiliary modules are removed, while an online calibration-based budget-aware deployment policy updates subnet risks from completed samples and maps runtime budgets to feasible subnets with negligible decision overhead. Experiments across multiple AI-RAN tasks, backbones, and foundation-model settings demonstrate superior performance--latency and performance--MAC Pareto fronts over representative elastic baselines. The online calibration policy further achieves the best or near-best deployable performance with negligible lookup overhead, validating both structure-masked predictive learning and budget-aware deployment for elastic AI-RAN inference.
\newpage
\bibliographystyle{IEEEtran}
\bibliography{reference}

\end{document}